\pdfoutput=1

\documentclass[11pt]{article}

\usepackage[preprint]{acl}
\usepackage{bbm}
\usepackage{amssymb, amsmath,fge}
\usepackage{booktabs}
\usepackage{latexsym}
\usepackage[most]{tcolorbox}
\usepackage{multirow}
\usepackage{enumitem}
\usepackage{subcaption}
\usepackage{float}

\usepackage[utf8]{inputenc}

\usepackage{microtype}

\usepackage{inconsolata}

\usepackage{graphicx}
\usepackage{rotating}
\newcommand\blfootnote[1]{%
  \begingroup
  \renewcommand\thefootnote{}\footnote{#1}%
  \addtocounter{footnote}{-1}%
  \endgroup
}
\title{Not All Ambiguities Are Created Equal: Characterizing Latent Ambiguity Signals via Layerwise Probing}

\author{
 \textbf{Adil Bahaj\textsuperscript{1}},
 \textbf{Mounir Ghogho\textsuperscript{1}},
\\
 \textsuperscript{1}College of Computing, University Mohammed VI Polytechnic
\\
}

\begin{document}
\maketitle
\blfootnote{Preprint.}
\begin{abstract}
Large Language Models (LLMs) typically return a single answer even for ambiguous prompts. We investigate whether information predictive of ambiguity is encoded in pre-answer hidden states by training lightweight probes across decoder layers of frozen Llama and Qwen models (0.8B--9B, base and instruction-tuned) using five benchmarks. Through exhaustive experiments, we demonstrate that: \textbf{(1) Depth:} Probe accuracy peaks in mid-to-late layers; \textbf{(2) Scale:} Performance gains are modest and largely, but not universally, monotonic across model sizes; \textbf{(3) Alignment:} Instruction-tuning yields inconsistent, dataset-dependent effects; and \textbf{(4) Data:} Ambiguity is hardest to detect when relying on external retrieval or multi-turn context.
\end{abstract}

\section{Introduction}
    Natural language prompts frequently exhibit systemic ambiguity, ranging from missing temporal anchors and indeterminate referents to domain-specific under-specification and conflicting premises. Yet, modern Large Language Models (LLMs) typically generate a single, highly confident response, masking the fact that the input legitimately supports multiple valid interpretations. Rather than proposing yet another superficial post-hoc ambiguity detector, this paper investigates a more fundamental question: is the information correlated with dataset-defined ambiguity labels already present within the model's pre-generation hidden states?

    Current system-level ambiguity detection heavily relies on output-level uncertainty estimates~\cite{kuhnsemantic}, consistency sampling~\cite{hou2024decomposing}, or verbalized self-confidence~\cite{tian2023just,lin2022teaching}. However, these behavioral metrics remain agnostic to whether ambiguity-relevant features are actively encoded during internal processing. Given that frozen LLM representations have been shown to encode latent knowledge~\cite{burns2022discovering}, factuality~\cite{azaria2023internal}, and early response-planning signals~\cite{dong2025emergent} prior to token generation, it is highly plausible that underlying ambiguity signals follow a similar paradigm. Consequently, we structure our inquiry around a core research question: \textit{What distinct types of ambiguity-related information are recoverable from pre-generation representations, and how does this recoverability depend on dataset characteristics and network depth?}
    
    Across diverse model architectures and benchmarks, our empirical analysis reveals four robust trends. First, probe accuracy scales with network depth, typically peaking within mid-to-late decoder layers before tapering off. Second, increasing model scale yields modest, dataset-dependent returns, while instruction tuning introduces localized and uneven gains. Most critically, recoverability is strictly governed by \textit{cue locality}: ambiguity is easily deciphered when diagnostic features reside in the immediate input (e.g., explicit lexical signals in Abg-SciQA), whereas datasets requiring external retrieval, multi-turn discourse, or implicit temporal grounding remain highly challenging. 

    \textbf{Scope of 'Signal'}: Throughout this paper, we use the term signal to mean statistically recoverable information (i.e., patterns in frozen hidden states that correlate with ambiguity labels). Following \cite{belinkov2019analysis} and \cite{liu2019linguistic}, we do not equate probe recoverability with causal functionality or explicit internal representation. Establishing whether ambiguity is computationally represented (in the sense of being used by the model during generation) requires selectivity controls and causal interventions beyond the scope of this study.
    
    In summary, our primary contributions are:
    \begin{itemize}
        \item \textbf{A Representation-Centric Characterization:} We provide a rigorous evaluation of how ambiguity signals materialize inside frozen representations, mapping their behavior across depth, scale, and training objectives across five heterogeneous benchmarks.
        \item \textbf{A Cross-Family Empirical Probing Evaluation:} We execute an extensive probing suite across two major architectural lineages to localize the exact layer dynamics of label-correlated ambiguity features.
        \item \textbf{Real-World Benchmark Validation:} we anchored our study exclusively in complex datasets that reflect the actual distribution of ambiguous prompts encountered by LLMs in deployment.
    \end{itemize}
\section{Previous Literature}
\subsection{LLM Probing}
    Probing is used to characterise the latent representations of LLMs. Probes have been used to detect hallucinations \cite{zhang2025icr}, Sycophancy \cite{papadatoslinear}, jailbreaking \cite{kirchfeatures, he2024jailbreaklens} and concept depth \cite{jin2024exploring}. Probing was also used in \cite{dong2025emergent} to identify whether pre-generation signals can predict output characteristics, showing the premeditative nature of LLM responses. In summary, probing has been used to identify, study and characterise many phenomena related to the input, output and internal processing of LLMs. In the context of ambiguity, to our knowledge, one work tries to characterise the discriminative power of LLM latent representations to identify ambiguous and non-ambiguous inputs \cite{park2025llms}. However, their definition of ambiguity doesn't capture true prompt/query ambiguity, but it focuses on task-specific ambiguity in NLI tasks quantified by annotator disagreement on the label of the examples.
    
\subsection{Ambiguity in LLMs}
    Ambiguity is an inherent problem in human communication, which has been transferred to human-machine interaction by the advent of LLMs. This problem is related to the underspecification of user input, making it interpretable in divergent meanings. To study ambiguity in LLMs, many benchmark datasets were proposed. AmbigQA \cite{min2020ambigqa} pairs plausible answers with question rewrites; CLAMBER \cite{zhang2024clamber} provides a taxonomy and evaluates both identification and clarification; TempAmbigQA \cite{piryani2024detecting} isolates temporal under-specification and frames detection as a first-class task; Abg-CoQA \cite{guo2021abg} supplies clarification turns for conversational ambiguity; and Abg-SciQA \cite{chen2025abg} contributes a large, type-annotated scientific benchmark.
    There are a plethora of works that focus on prompt ambiguity detection. Hou et al. \cite{hou2024decomposing} approach the problem through uncertainty quantification, using aleatoric uncertainty in LLM answers as an indicator of potential ambiguity. Kuhn et al. \cite{kuhnsemantic} similarly compute output entropy as a proxy for input uncertainty. Tian et al. \cite{tian2023just} propose eliciting a model’s ambiguity judgment via scalar scores, a method adapted by Hou et al. to measure LLM confidence. Shi et al. \cite{shi2025ambiguity} study context-dependent ambiguity, analysing how the surrounding context affects interpretability, while Piryani et al. \cite{piryani2024detecting} focus on temporal ambiguity in questions. Generally, these works quantify prompt ambiguity based on how consistent the answers of LLMs are to clarified variations of the input prompt \cite{hou2024decomposing, kuhnsemantic, tian2023just}, which can be sensitive to prompt engineering and may not capture the inherent ability of LLMs to discern ambiguity.

\section{Methodology}
    The main objective of this study is to verify and quantify the latent abilities of LLMs to distinguish between ambiguous and unambiguous inputs. To do so, we extract the hidden states of the last input token at each layer for different models on different labelled ambiguity datasets' prompts. Then we train classifiers to distinguish between ambiguous and unambiguous hidden states, which are tested on held-out subsets of different datasets.
    
    \subsection{Ambiguity Datasets}
    \label{sec:ambig}
    We evaluate five benchmarks spanning open-domain queries, conversational settings, temporal underspecification, and scientific comprehension. We distinguish input-local ambiguity, where cues such as lexical polysemy, explicit contradiction, or taxonomic labels reside in the question–passage pair, from non-local ambiguity, which requires external retrieval, prior conversational turns, or implicit temporal grounding. Abg-SciQA is input-local: passages are explicitly revised to support multiple answers. CLAMBER spans the local–non-local spectrum: its Linguistic Ambiguity (LA) subclass is input-local (lexical polysemy), whereas its Missing Context (MC) subclass is non-local. AmbigQA, TempAmbigQA, and Abg-CoQA are non-local, depending on external evidence, temporal context, and dialogue history, respectively.
    
    \subsection{LLM Models}
    In order to study how model size and training affect ambiguity detection, we use open-weight models from the Llama and Qwen families spanning small and mid-scale checkpoints and both pretraining-only (base) and instruction-tuned variants. Concretely, our suite comprises two families: (i) Llama-3.2-1B/3B and Llama-3-8B; and (ii) Qwen3.5-0.8B/2B/4B/9B, each evaluated in "base" and "instruction" form. To isolate representation-level effects of scale and training, we keep inference conditions constant across models (no external retrieval or tool use; identical prompt formatting per variant) and treat “base vs. instruct” as the principal tuning factor. We freeze all network weights and extract the last-token hidden state at every layer for each prompt before any generation.
    
    \subsection{Neural Probe for Ambiguity Classification}
    Operationally, for each layer \(\ell\) we extract the last-token vector \(h_\ell \in \mathbb{R}^d\) from \(Z_\ell \in \mathbb{R}^{n\times d}\) corresponding to an input \(x_{1:n}\), and train an auxiliary probe with one hidden layer of width \(m\) and a ReLU nonlinearity followed by a scalar output:
    \[
    s_\ell = w_\ell^\top\,\mathrm{ReLU}(V_\ell\,h_\ell + b_\ell) + \beta_\ell,
    \]
    where \(V_\ell, b_\ell, w_\ell, \beta_\ell\) are learnable probe parameters. Interpreting \(s_\ell\) as the natural parameter of a Bernoulli conditional distribution over \(Y\), we map it to a probability
    \[
    \hat{p}(Y{=}1\mid h_\ell) = \sigma(s_\ell) = \frac{1}{1+\mathrm{e}^{-s_\ell}},
    \]
    with \(\hat{p}(Y{=}0\mid h_\ell) = 1-\sigma(s_\ell)\). The parameters of $l$th layer classifier are estimated by minimising the corresponding average negative log-likelihood (binary cross-entropy) over \(N\) examples:
    \[
    \mathcal{L}_\ell = -\frac{1}{N}\sum_{i=1}^N\big[y_i\log\sigma(s_\ell^i) + (1-y_i)\log(1-\sigma(s_\ell^i))\big],
    \]
    where $s_l^i$ and $y_l^i$ are the predicted output and the label of the $i$th input respectively. Within this controlled probing setup, comparative probe accuracy across layers reflects differences in how readily ambiguity-related signals are extractable from the fixed last-token representations.
    \paragraph{Why the last token?}
    We extract the last-token hidden state at each layer because causal masking ensures it is the sole position attending to all preceding tokens in the full sequence, providing a fixed-dimensional, parameter-free readout of sequence-level information~\cite{tang2024pooling,gao2024lasttoken}. Mean pooling is statistically problematic for causal models since each token's hidden state reflects only its prefix, making cross-token averaging unjustified without bidirectional attention or repetition~\cite{wang2026truth,behnamghader2024llm2vec,springer2025}. Last-token pooling is the established default in production embedding and classification systems~\cite{tang2024pooling,gao2024lasttoken}, and prior work shows it encodes global pre-generation response-planning signals~\cite{dong2025emergent}. This choice satisfies three methodological constraints: it accommodates variable sequence lengths, avoids introducing trainable parameters that would violate controlled probing, and provides a consistent coordinate across all layers for depth profiling. An ablation of alternative pooling strategies (section \ref{sec:pool}) showed negligible performance differences.
    
\section{Empirical Study}
\begin{table*}[htbp]
        \centering
        \begin{tabular}{lrrrrrr}
        \toprule
         & & & \multicolumn{3}{r}{splits} \\
         \cline{5-7}
         dataset & total count & unambiguous & ambiguous & train & val & test \\
        \midrule
        AmbigQA & 12038 & 6221 & 5817 & 7222 & 2408 & 2408 \\
        TempAmbigQA & 8162 & 4283 & 3879 & 4897 & 1633 & 1632 \\
        Abg-CoQA & 1988 & 994 & 994 & 1192 & 398 & 398 \\
        Clamber & 3202 & 1601 & 1601 & 1921 & 641 & 640 \\
        Abg-SciQA & 7054 & 3527 & 3527 & 4232 & 1411 & 1411 \\
        \bottomrule
        \end{tabular}
        \caption{Summary statistics for the different datasets.}
        \label{tab:datastats}
    \end{table*}
\begin{table}[htbp]
    \centering
    \small
    \rotatebox{90}{%
    \begin{tabular}{l|l|l|l|l|l|l|l|l|l|l}
    \toprule
    Model & \multicolumn{2}{c}{Abg-CoQA} & \multicolumn{2}{c}{Abg-SciQA} & \multicolumn{2}{c}{AmbigQA} & \multicolumn{2}{c}{Clamber} & \multicolumn{2}{c}{TempAmbigQA} \\
    & mean & 95\% CI & mean & 95\% CI & mean & 95\% CI & mean & 95\% CI & mean & 95\% CI \\
    \midrule
    Llama-3.2-1b-b & 64.12 & [63.07, 65.17] & 99.94 & [99.93, 99.95] & 64.45 & [63.84, 65.06] & 77.31 & [77.05, 77.57] & 79.40 & [78.49, 80.31] \\
    Llama-3.2-1b-i & 64.27 & [63.59, 64.95] & 99.94 & [99.90, 99.98] & 65.47 & [65.13, 65.81] & 78.19 & [77.52, 78.86] & 80.17 & [79.81, 80.53] \\
    Llama-3.2-3b-b & 64.17 & [62.70, 65.64] & 99.96 & [99.94, 99.98] & 65.14 & [64.57, 65.71] & 79.34 & [77.71, 80.97] & 79.57 & [79.18, 79.96] \\
    Llama-3.2-3b-i & 65.58 & [64.81, 66.35] & 99.96 & [99.93, 99.99] & 66.55 & [65.97, 67.13] & 78.00 & [77.31, 78.69] & 80.02 & [79.60, 80.44] \\
    Llama-3-8b-b & 63.77 & [62.88, 64.66] & 99.96 & [99.94, 99.98] & 66.16 & [65.80, 66.52] & 79.97 & [79.53, 80.41] & 79.91 & [79.24, 80.58] \\
    Llama-3-8b-i & 66.68 & [65.75, 67.61] & \textbf{99.97} & [99.94, 100.00] & \textbf{66.79} & [66.42, 67.16] & 80.25 & [79.42, 81.08] & 80.91 & [80.76, 81.06] \\
    Qwen3.5-0.8b-b & 63.02 & [61.74, 64.30] & 99.96 & [99.93, 99.99] & 64.14 & [63.72, 64.56] & 78.06 & [77.18, 78.94] & 78.85 & [78.41, 79.29] \\
    Qwen3.5-0.8b-i & 63.57 & [62.99, 64.15] & 99.93 & [99.89, 99.97] & 64.38 & [64.03, 64.73] & 77.53 & [76.83, 78.23] & 78.76 & [78.30, 79.22] \\
    Qwen3.5-2b-b & 64.22 & [63.26, 65.18] & \textbf{99.97} & [99.95, 99.99] & 65.03 & [64.39, 65.67] & 78.16 & [77.66, 78.66] & 80.55 & [80.41, 80.69] \\
    Qwen3.5-2b-i & 65.03 & [64.13, 65.93] & 99.94 & [99.90, 99.98] & 65.36 & [64.93, 65.79] & 78.44 & [78.10, 78.78] & 80.48 & [80.17, 80.79] \\
    Qwen3.5-4b-b & 63.52 & [62.93, 64.11] & \textbf{99.97} & [99.95, 99.99] & 65.91 & [65.62, 66.20] & 79.09 & [78.63, 79.55] & 80.83 & [80.20, 81.46] \\
    Qwen3.5-4b-i & \textbf{66.88} & [66.39, 67.37] & 99.96 & [99.93, 99.99] & 65.55 & [65.13, 65.97] & 79.03 & [78.30, 79.76] & 80.59 & [80.25, 80.93] \\
    Qwen3.5-9b-b & 63.87 & [63.21, 64.53] & \textbf{99.97} & [99.95, 99.99] & 66.59 & [65.99, 67.19] & 79.81 & [79.31, 80.31] & \textbf{80.94} & [80.61, 81.27] \\
    Qwen3.5-9b-i & 65.18 & [64.50, 65.86] & 99.96 & [99.94, 99.98] & 66.54 & [66.03, 67.05] & \textbf{80.34} & [80.10, 80.58] & 80.86 & [80.31, 81.41] \\
    \bottomrule
    \end{tabular}
    }
    \caption{The highest observed accuracy on all datasets for all models on all layers and hyperparameter combinations. We report the mean and 95\% confidence interval (CI = $\bar{x} \pm t_{0.025,19} \times \text{SE}$, where SE = SD/$\sqrt{20}$ and $t_{0.025,19} = 2.093$).}
    \label{tab:maintable}
\end{table}

    \begin{figure*}[htbp]
        \centering
        \includegraphics[scale=0.35]{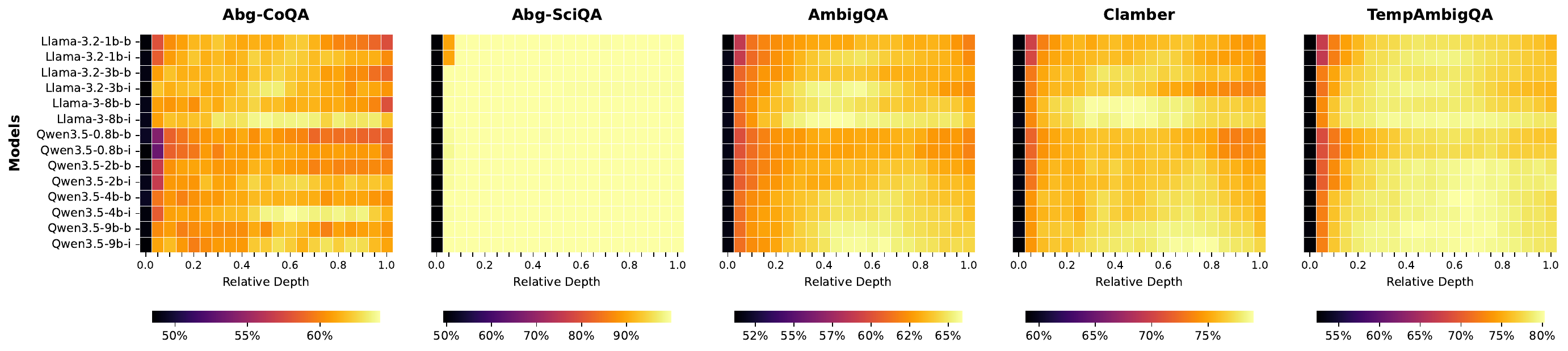}
        \caption{Layerwise probe accuracy heatmaps across datasets and models. Each column represents one dataset; rows correspond to models (Llama family: top 6; Qwen family: bottom 8). The x-axis shows relative depth (layer index / total layers) to normalise across architectures with different depths. Colour intensity indicates probe accuracy. Brighter yellow indicates higher accuracy. Colour scales differ from one dataset to another to accommodate performance variations.}
        \label{fig:layerperf}
    \end{figure*}

    \begin{table*}[htbp]
        \centering
        \scalebox{0.9}{
        \begin{tabular}{llllllll}
        \toprule
        kind & label & \multicolumn{2}{r}{F1} & \multicolumn{2}{r}{Accuracy (A)} & \multicolumn{2}{r}{Accuracy (U)} \\
         &  & mean & std & mean & std & mean & std \\
         &  &  &  &  &  &  &  \\
        \midrule
        all & all & 77.49 & 0.44 & 79.33 & 1.00 & 75.66 & 0.87 \\
        \cline{1-8}
        \multirow[t]{3}{*}{category} & FD & 80.45 & 0.68 & 79.11 & 1.44 & 81.81 & 1.14 \\
         & LA & 89.34 & 0.55 & 89.32 & 1.17 & 89.38 & 1.10 \\
         & MC & 70.03 & 0.61 & 74.46 & 1.37 & 65.74 & 1.22 \\
        \cline{1-8}
        \multirow[t]{9}{*}{subclass} & ICL & 99.98 & 0.02 & 99.97 & 0.05 & 100.00 & 0.00 \\
         & NK & 60.83 & 1.36 & 58.25 & 2.87 & 63.62 & 2.29 \\
         & co-reference & 82.59 & 1.09 & 82.85 & 2.53 & 82.35 & 2.00 \\
         & none & \_  & \_ & \_ & \_ & 65.74 & 1.22 \\
         & polysemy & 96.09 & 0.54 & 95.78 & 0.79 & 96.40 & 0.69 \\
         & what & 40.71 & 0.76 & 68.76 & 2.13 & \_ & \_ \\
         & when & 43.77 & 0.42 & 77.90 & 1.33 & \_ & \_ \\
         & where & 45.05 & 0.47 & 82.03 & 1.56 & \_ & \_ \\
         & whom & 40.87 & 0.69 & 69.17 & 1.96 & \_ & \_ \\
        \cline{1-8}
        \bottomrule
        \end{tabular}}
        \caption{A table summarising the average performance of all the models on the Clamber \cite{zhang2024clamber} dataset stratified by the different categories and subcategories of the dataset elements. All represent the overall performance on the full dataset. Clamber has 3 main categories: Epistemic Misalignment (FD), Linguistic Ambiguity (LA) and Missing Context (MC). Each one of these three categories has subclasses: WHOM (whom), WHAT (what), WHEN (when), WHERE (where), UNFAMILIAR (NK), CONTRADICTION (ICL), SEMANTIC (co-reference), LEXICAL (polysemy). (A) and (U) represent performance on ambiguous and unambiguous subsets of each data group. The "none" subgroup in the dataset doesn't contain any ambiguous instances.}
        \label{tab:clamberdetails}
    \end{table*}
\subsection{Experimental setting}
    
    \subsubsection{Main Setting}
    
    We employ the same datasets that we already described in section \ref{sec:ambig}. However, due to the severe imbalance of the Abg-CoQA and Abg-SciQA datasets, we under-sampled the majority class in each one of these datasets by randomly selecting a subset of the majority class to match the size of the minority class. We chose a 60/20/20 split for train, test and validation. Table \ref{tab:datastats} summarises key dataset stats. For each dataset, model and model layer, we conduct 20 runs for each set of hyperparameter combinations, where each run has a different preset data split specified using a fixed random seed to avoid test-set selection bias. We report the mean and corresponding 95\% confidence interval (CI) over 20 runs on the test set, using the hyperparameter configuration that achieved the best performance on the validation set for the same runs. The CIs are computed as $\bar{x} \pm t_{0.025,19} \times \text{SE}$, where $\bar{x}$ is the sample mean, $\text{SE} = s/\sqrt{20}$ is the standard error, $s$ is the sample standard deviation, and $t_{0.025,19} = 2.093$ is the critical value from the $t$-distribution with 19 degrees of freedom. In each run, the training is stopped if the model's performance doesn't improve on the validation set for 60 consecutive epochs.
    
    We experimented with the following hyperparameters: learning rate (lr): $\{1\times 10^{-4}, 5\times 10^{-4}\}$, hidden size (m): $\{50, 120, 140, 200\}$, batch size (b): $\{200\}$\footnote{The fixed batch size was chosen by design, as our preliminary experiments showed that varying it does not significantly affect performance. Consequently, we decided to fix it to reduce the search space.}. The optimal hyperparameters are selected through an exhaustive grid search strategy. The results of these experiments are shown in table \ref{tab:maintable} and figure \ref{fig:layerperf}.
    
    \subsubsection{Ablation Studies}
     \paragraph{CLAMBER Analysis} To get a more granular view of the kinds of ambiguity that LLMs can capture, we used the CLAMBER \cite{zhang2024clamber} dataset, which provides a detailed taxonomy of ambiguity types. Due to the small dataset size, we employed a stratified 5-fold cross-validation setting, where the data is split into $k$-folds with balanced class numbers. In each run, the data is split such that $k-1$ folds are reserved for training and validation, and one for testing. This is done consecutively until the full dataset is evaluated. The models trained for each fold split are independent of each other. We use the optimal hyperparameters that we obtained from the main experimental setting for each model, including the best-performing layer, learning rate and hidden size. The results of this experiment are shown in Table~\ref {tab:clamberdetails}.
     \paragraph{Pooling Analysis} To assess the effect of pooling strategies on probe performance, we experimented with max, mean, attention and last-token pooling strategies using the Llama-3.2-1B model hidden representations for the CLAMBER dataset. We used the same hyperparameter basket that we used for the original experiments. For each hyperparameter combination, we ran the experiment 20 times and reported the mean and standard deviation.
     
\subsection{Results and Analysis}
 The core empirical findings are presented in Table~\ref{tab:maintable} (main results), Figure~\ref{fig:layerperf} (layerwise depth profiles), and Table~\ref{tab:clamberdetails} (fine-grained ambiguity-type breakdown on CLAMBER). Tables~\ref{tab:bestphllama} and \ref{tab:bestphqwen} in the appendix, which report the best-performing probe hyperparameters (layer, hidden width, and learning rate) for the Llama and Qwen families respectively, together with the statistical comparison tables (Table~\ref{tab:all_comparisons_base_v_inst} (base vs.\ instruction-tuned), Table~\ref{tab:all_comparisons_bonus} (cross-family), and Table~\ref{tab:cross_scale} (adjacent-scale within-family)) are provided in the appendix.
\subsubsection{Main Findings}
\label{sec:main findings}

Table~\ref{tab:maintable} reports the highest probe accuracy achieved for each model/dataset pair, averaged over $N=20$ independent runs with $95\%$ confidence intervals (CIs). Three broad patterns emerge immediately. First, \textbf{dataset properties dominate the recoverability ceiling}: Abg-SciQA yields near-ceiling accuracy across all models (mean $99.96\%$), whereas AmbigQA, Abg-CoQA, and (to a lesser extent) CLAMBER and TempAmbigQA, remain in the mid-to-high $60$s-$80$s. Second, \textbf{probe accuracy generally increases with depth}, peaking in mid-to-late layers, though the exact layer varies by dataset and architecture (see Figure~\ref{fig:layerperf} and Tables~\ref{tab:bestphllama}, \ref{tab:bestphqwen} in the appendix). Third, \textbf{scale and instruction-tuning exert modest and inconsistent effects}, with no universal monotonic improvement as capacity increases.

\subsubsection{Where the Signal Lives: Depth Profiles}
\label{sec:depth}

Figure~\ref{fig:layerperf} visualises layerwise probe accuracy as a function of relative depth (layer index divided by total layers). For most datasets, the first layer performs at chance level (black cells in the heatmaps), indicating that shallow lexical features alone are insufficient for ambiguity detection. Accuracy rises steadily through the middle layers and peaks in the intermediate-to-late range, consistent with the hypothesis that deeper layers integrate contextualised semantic and world-knowledge representations necessary for discerning ambiguity. Abg-SciQA is a notable exception: because its ambiguity is explicitly constructed into the passage via textual revision, strong cues are accessible even in early-to-mid layers (e.g., layer $3$-$4$ for several Qwen checkpoints; Table~\ref{tab:bestphqwen}), yielding near-ceiling accuracy throughout most of the depth profile.

CLAMBER and TempAmbiQA tend to peak in late layers: Qwen 3.5-4B and 3.5-9B peak at layers 24 and 20 on CLAMBER, respectively, while Llama 3-8B peaks at layers 17 (base) and 23 (instruct) on TempAmbiQA, implying that detecting category-level or temporally underspecified ambiguity requires deep contextual integration. AmbigQA and Abg-CoQA exhibit more diffuse profiles, with peaks distributed across the mid-to-late range, reflecting the heterogeneity of retrieval-dependent and discourse-dependent cues. Tables~\ref{tab:bestphllama} and \ref{tab:bestphqwen} (in the appendix) corroborate this quantitatively: no single layer is universally optimal, and the best-performing hyperparameter configuration is dataset- and model-specific. Neither the hidden width nor the learning rate converges to a universal optimum; the selected hidden sizes vary from $50$ to $200$ across settings, underscoring the value of the exhaustive search strategy.

\subsubsection{Scale Effects}
\label{sec:scale}

Table~\ref{tab:cross_scale} (in the appendix) presents Welch--Satterthwaite comparisons across adjacent scales within each family ($\Delta = \text{Mean}_{\text{smaller}} - \text{Mean}_{\text{larger}}$). The effect of scale is \emph{dataset-dependent and largely, but not universally, monotonic}. On AmbigQA, CLAMBER, and TempAmbigQA, moving to larger checkpoints tends to yield incremental gains: for example, Llama 3.2-3B base to 3-8B base on AmbigQA ($\Delta = -1.02$, $p = .0032$), and Qwen 3.5-2B to 4B base on CLAMBER ($\Delta = -0.93$, $p = .0068$). Similarly, Qwen 3.5-0.8B to 2B instruct on TempAmbigQA shows a significant gain ($\Delta = -1.72$, $p < .001$).

However, we observe a clear non-monotonicity on Abg-CoQA within the Qwen instruct family: while 0.8B $\rightarrow$ 2B ($\Delta = -1.46$, $p = .0076$) and 2B $\rightarrow$ 4B ($\Delta = -1.85$, $p < .001$) both favour larger models, the 4B checkpoint significantly outperforms the 9B variant ($\Delta = 1.70$, $p < .001$), producing a mid-scale peak. This can potentially be attributed to over-alignment \cite{guo2025position} or representational shifts in deep conversational contexts \cite{dongre2025drift}. For the Qwen base family on Abg-CoQA, the 2B checkpoint is numerically highest ($64.22$), but the adjacent comparisons do not reach significance ($0.8$B vs.\ $2$B: $p = .1255$; $2$B vs.\ $4$B: $p = .2034$), suggesting that the mid-scale trend is most pronounced under instruction tuning. Variance ratios (VR) in Table~\ref{tab:cross_scale} further reveal substantial heteroscedasticity across scales (VR $> 2$ in several comparisons, marked with $\dagger$), reinforcing the statistical rationale for Welch's procedure.

\subsubsection{Instruction-Tuning Effects}
\label{sec:instruction}

Table~\ref{tab:all_comparisons_base_v_inst} (in the appendix) compares base and instruction-tuned variants ($\Delta = \text{Mean}_{\text{base}} - \text{Mean}_{\text{instruct}}$). Instruction tuning produces \emph{small, inconsistent, and dataset-dependent} shifts; no model shows uniform gains across all five benchmarks. On Llama 3-8B, tuned checkpoints significantly outperform base counterparts on Abg-CoQA ($\Delta = -2.91$, $p < .001$, Hedges' $g = -1.466$), and TempAmbigQA ($\Delta = -1.00$, $p = .0060$), with a marginal uncorrected trend on AmbigQA ($\Delta=-0.63 , p=.0154$) that did not survive Benjamini–Hochberg FDR correction, and null effects on Abg-SciQA and CLAMBER. Smaller Llama checkpoints show significant benefits only on AmbigQA (1B: $\Delta = -1.02$, $p = .0046$; 3B: $\Delta = -1.41$, $p = .0008$).

For the Qwen family, significant improvements are confined to Abg-CoQA at the 4B and 9B scales ($\Delta = -3.36$, $p < .001$, $g = -2.864$; and $\Delta = -1.31$, $p = .0064$, respectively). No other dataset shows a significant base-instruct difference for Qwen after FDR correction. These results suggest that alignment does not uniformly enhance the accessibility of ambiguity-related signals in frozen representations; rather, its impact depends on how the tuning data interacts with the target ambiguity type.

\subsubsection{Cross-Family Generalisation}
\label{sec:cross-family}

Table~\ref{tab:all_comparisons_bonus} (in the appendix) compares matched-scale pairs across the Llama and Qwen families ($\Delta = \text{Mean}_{\text{Llama}} - \text{Mean}_{\text{Qwen}}$). The majority of comparisons are non-significant after Benjamini--Hochberg FDR correction, failing to establish a systematic, family-wide performance dominance across all benchmarks. Llama instruct variants outperform matched Qwen checkpoints on AmbigQA at all scales (e.g., Llama 3-8B instruct vs.\ Qwen 3.5-4B instruct: $\Delta = 1.24$, $p < .001$; Llama 3.2-3B instruct vs.\ Qwen 3.5-2B instruct: $\Delta = 1.19$, $p = .0014$) and on CLAMBER (Llama 3-8B vs.\ Qwen 3.5-4B: $\Delta = 0.88$, $p = .0062$; Llama 3-8B instruct vs.\ Qwen 3.5-4B instruct: $\Delta = 1.22$, $p = .0272$). Llama 3-8B instruct also outperforms Qwen 3.5-9B instruct on Abg-CoQA ($\Delta = 1.50$, $p = .0099$).

Conversely, Qwen base variants outperform matched Llama checkpoints on TempAmbigQA (Qwen 3.5-2B vs.\ Llama 3.2-3B: $\Delta = -0.98$, $p < .001$; Qwen 3.5-9B vs.\ Llama 3-8B: $\Delta = -1.03$, $p = .0075$). The absence of a systematic family-wide advantage suggests that the depth and recoverability patterns observed generalize across the dominant post-2023 transformer design instantiated by both families (GQA, SwiGLU, RoPE, RMSNorm). Whether these patterns hold for architecturally divergent variants (e.g., models with differing attention mechanisms, normalization schemes, or training recipes) remains an open question.

\subsubsection{Dataset Characteristics and Ambiguity Types}
\label{sec:data characteristics}

The five benchmarks span a wide recoverability spectrum, and this variation is governed by how locally observable the disambiguating cues are. Abg-SciQA approaches ceiling because its ambiguity is \emph{input-local}: passages are explicitly revised to support two textually grounded answers, furnishing strong lexical and syntactic cues in the immediate prompt. At the other extreme, AmbigQA (retrieval-dependent), Abg-CoQA (multi-turn discourse), and TempAmbigQA (implicit temporal grounding) yield substantially lower accuracy because disambiguation requires information beyond the last-token hidden state: external knowledge, prior conversational turns, or unstated temporal frames.

Table~\ref{tab:clamberdetails} offers a granular view via the CLAMBER taxonomy. Linguistic Ambiguity (LA) and its associated lexical polysemy subclass are detected with high accuracy (F1 $89.34\%$ and $96.09\%$, respectively), reflecting the salience of input-local lexical cues. By contrast, Missing Context (MC) and its associated WH-question subclasses (what, when, where, whom) are substantially harder (F1 ranging from $40.71\%$ to $45.05\%$), as is the "none" subgroup, which contains no ambiguous instances. Epistemic Misalignment (FD) and co-reference ambiguity sit in between (F1 $80.45\%$ and $82.59\%$, respectively). This stratification confirms that the ease of ambiguity detection from frozen representations is strongly governed by whether the relevant cues are present in the immediate input or depend on external context.

\subsubsection{Pooling Strategies Ablation}
\label{sec:pool}
Tables \ref{tab:clam_perf} and \ref{tab:clam_oh} show the results of different pooling strategies on CLAMBER on the Llama-3.2-1B model. As shown in the results, the different strategies offer no significant advantage over the last-token pooling for ambiguity classification.

    \begin{table}[h]
        \centering
        \begin{tabular}{lrrrr}
        \toprule
        Pooling & \multicolumn{2}{c}{Accuracy (\%)} & \multicolumn{2}{c}{F1 Macro (\%)} \\
         & Mean & Std & Mean & Std \\
        \midrule
        attention & 78.12 & 1.79 & 78.07 & 1.81 \\
        mean & 77.88 & 1.31 & 77.82 & 1.37 \\
        last & 77.44 & 1.23 & 77.40 & 1.24 \\
        max & 77.06 & 1.30 & 77.04 & 1.31 \\
        \bottomrule
        \end{tabular}
        \caption{Performance Metrics for the CLAMBER dataset using the Llama-3.2-1B layer representations.}
        \label{tab:clam_perf}
    \end{table}

        \begin{table}[h]
            \centering
            \begin{tabular}{lrrr}
            \toprule
            Pooling & layer & num\_hidden & lr \\
            \midrule
            attention & 9 & 200 & 0.0005 \\
            mean & 16 & 120 & 0.0001 \\
            last & 11 & 140 & 0.0001 \\
            max & 8 & 50 & 0.0005 \\
            \bottomrule
            \end{tabular}
            \caption{Optimal Hyperparameters for the CLAMBER dataset using the Llama-3.2-1B layer representations.}
            \label{tab:clam_oh}
        \end{table}

\section{Conclusion}
    Pre-generation representations contain signals correlated with dataset-defined ambiguity, with recoverability strongly modulated by how locally observable those signals are in the input. \textbf{Scale helps, but modestly and largely, but not universally, monotonic}: moving 1B→3B→8B (Llama) or 0.8B→2B→4B→9B (Qwen) yields incremental gains on AmbigQA, CLAMBER, and TempAmbigQA, but mid-scale Qwen checkpoints peak on Abg-CoQA while larger ones regress, in line with \textbf{scaling-law trends}; Instruction tuning does not yield consistent accuracy improvements under probing. \textbf{The data ultimately set the ceiling}. Ambiguity is easiest to detect when cues are local to the input (typed, question-level signals as in CLAMBER), and hardest when it depends on knowledge access and temporal grounding (e.g. external retrieval (AmbigQA), multi-turn discourse (Abg-CoQA), or unstated temporal frames (TempAmbigQA)). The intermediate aggregate performance of CLAMBER (F1 77.49\%) is not a deviation from this pattern; it is the expected average of high-recoverability local subclasses (LA F1 89.34\%) and low-recoverability non-local subclasses (MC F1 70.03\%). This explains why some settings approach the ceiling while others remain mid/low.
\section{Limitations}
    As noted in the introduction, our probing framework treats recoverability as evidence of encoding, not causal functionality \cite{belinkov2019analysis}. High probe accuracy therefore indicates that ambiguity-correlated information is present in frozen states, not that the model explicitly represents ambiguity in a self-aware or functionally deployed manner. Future work could combine our depth profiles with causal interventions (e.g., representation editing) to test whether these layers are necessary for ambiguity-sensitive generation.

\bibliography{custom}

\newpage

\appendix

\section{LLM Use}
    In addition to using the LLMs for the experiments, we used different LLMs for coding assistance and for writing assistance.
    
\section{Artifact Licenses}
    All the data that we used is open-source and made publicly available for non-commercial use.

\section{Datasets}
    To cover the breadth of ambiguity phenomena studied in prior work, we draw on five complementary datasets that vary in scale, what “ambiguity” they foreground, and the granularity of their supervision. Together, they span single-turn open-domain queries, multi-turn conversational settings, temporally under-specified questions, and domain-specific scientific comprehension. These datasets vary in how locally observable their ambiguity cues are in the provided input. We distinguish between (i) input-local ambiguity, where cues such as lexical polysemy, explicit contradiction, or well-typed taxonomic labels are present in the question–passage pair itself; and (ii) non-local ambiguity, where disambiguation requires information beyond the immediate input, such as external retrieval, prior conversational turns, or implicit temporal grounding. This framing aligns with our goal of probing whether last-token hidden states carry separable signals when the model must rely solely on the provided text and its parametric knowledge.
    \begin{itemize}
        \item AmbigQA: The AmbigQA dataset is designed to handle open-domain question ambiguity by requiring multiple equally plausible answers and a minimal disambiguated rewrite for each interpretation. Ambiguity is defined at the query level, meaning a single question can have multiple interpretations, but this ambiguity is often retrieval-dependent and may only become clear after consulting external evidence rather than from the question text alone.
        \item CLAMBER: This benchmark focuses on ambiguous user queries, categorising ambiguity into three dimensions: Epistemic Misalignment, Linguistic Ambiguity, and Missing Context, with eight fine-grained categories. Each instance includes the original query, a binary ambiguity label, and a clarifying question, making the dataset explicitly query-centric. 
        \item TempAmbigQA: A manually labelled dataset of 8,162 questions focusing on temporal ambiguity, drawn from ArchivalQA, SituatedQA, and AmbigQA. It labels each question as temporally ambiguous or unambiguous, where ambiguity arises from implicit temporal underspecification and may not be evident from the question text alone.
        \item Abg-CoQA: A context-dependent ambiguity dataset built on CoQA passages and conversation history, covering coreference, event, temporal, and answer-type ambiguity, often only identifiable using the story and dialogue context.
        \item Abg-SciQA: A scientific reading-comprehension benchmark with four types of ambiguity. Notably, ambiguous instances are constructed by revising passages to explicitly support multiple plausible answers, making ambiguity cues locally present in the question-passage pair despite the 'Contextual' type label.
    \end{itemize}

\section{Best Hyperparameters and Layer per Model and Dataset}
    Tables \ref{tab:bestphllama} and \ref{tab:bestphqwen} enumerates, for every dataset (Abg-CoQA, Abg-SciQA, AmbigQA, CLAMBER, TempAmbigQA) and model variant, the single probe setup (i.e. layer, hidden width, learning rate) that performed best in the search. Practically, “Layer” is the LLM layer whose last-token state yielded the highest probe accuracy for that setting; “Hidden” is the MLP probe’s hidden size; and “lr” is the probe optimiser’s learning rate. Two observations stand out. First, the optimal layer is not uniform: it ranges from early-to-mid layers (e.g., layer 3–4 for Abg-SciQA on several Qwen checkpoints) to late layers (e.g., layer 21–24 for CLAMBER on Qwen 4B/9B), confirming that ambiguity signals peak at different depths depending on both the dataset and the model family. Second, neither the hidden width nor the learning rate converges to a single universal optimum; instead, the search selects different combinations across settings, with smaller widths (50–120) often sufficing for near-ceiling datasets such as Abg-SciQA, whereas larger widths (140–200) tend to be chosen for harder, context-heavy datasets such as Abg-CoQA. This variability underscores that the accessibility of ambiguity-related information is not only depth-dependent but also sensitive to probe capacity and optimisation dynamics, justifying the exhaustive search strategy rather than a one-size-fits-all probe design.

\section{Ensuring Statistical Significance of the Results}
\paragraph{Confidence Intervals for Individual Accuracy Estimates.}
We report 95\% confidence intervals (CIs) for all probe accuracy estimates to quantify the uncertainty arising from finite replication. Each reported mean is computed over $N=20$ independent experimental runs, with each run using a distinct random seed for data splitting and probe initialisation. The CI is constructed using the $t$-distribution as $\bar{x} \pm t_{0.025,\,\text{df}} \times \text{SE}$, where $\bar{x}$ is the sample mean, $\text{SE} = s / \sqrt{N}$ is the standard error of the mean, $s$ is the sample standard deviation, and $t_{0.025,\,\text{df}}$ is the two-tailed critical value from the $t$-distribution with $\text{df} = N-1$ degrees of freedom. With $N=20$ runs, $\text{df}=19$ and $t_{0.025,19} = 2.093$, which yields CIs approximately $6.7\%$ wider than the asymptotic normal approximation ($z_{0.025}=1.96$) and provides appropriate frequentist coverage for small-to-moderate samples \citep{student1908probable}. This approach follows recommendations in the statistical reform literature \citep{cumming2001primer,cumming2014new}, which advocate replacing point estimates and $p$-values with interval estimates to prevent overconfident interpretation of noisy measurements. We note that these CIs capture sampling variability in our experimental protocol (random seeds, data splits, and probe initialisation) but do not encompass all sources of uncertainty, such as model checkpoint variation or dataset construction artefacts.

\paragraph{Welch--Satterthwaite Tests for Cross-Model Comparisons.}
To assess whether observed differences in probe accuracy between model variants (e.g., base vs.~instruction-tuned, or Llama vs.~Qwen families) reflect systematic effects rather than sampling variation, we conduct two-sample $t$-tests using Welch's procedure for unequal variances \citep{welch1947generalization,satterthwaite1946approximate}. The test statistic is computed as
\begin{equation}
t = \frac{\bar{x}_1 - \bar{x}_2}{\sqrt{\text{SE}_1^2 + \text{SE}_2^2}},
\quad \text{where} \quad \text{SE}_i = \frac{s_i}{\sqrt{N_i}},
\end{equation}
and the degrees of freedom are approximated by the Welch--Satterthwaite equation
\begin{equation}
\text{df} \approx \frac{(\text{SE}_1^2 + \text{SE}_2^2)^2}{\frac{\text{SE}_1^4}{N_1-1} + \frac{\text{SE}_2^4}{N_2-1}}.
\end{equation}
This formulation is preferable to the standard Student's $t$-test because it does not assume homogeneity of variance, a critical consideration in our setting, where probe accuracy variance differs by an order of magnitude across datasets (e.g., $\text{SD} \approx 0.05$ for Abg-SciQA vs.~$\text{SD} \approx 2.5$ for Abg-CoQA). Welch's test has been shown to maintain Type I error rates close to nominal levels under heteroscedasticity and is now recommended as the default procedure for independent two-group comparisons in behavioural and computational sciences \citep{delacre2017psychologists,ruxton2006unequal}. In the NLP probing literature, similar procedures have been adopted to compare layer-wise representation quality across architectures \citep{belinkov2019analysis,liu2019linguistic}. We report two-tailed $p$-values and 95\% CIs for the difference in means, with the latter computed as $(\bar{x}_1 - \bar{x}_2) \pm t_{0.025,\,\text{df}} \times \sqrt{\text{SE}_1^2 + \text{SE}_2^2}$.

\paragraph{Power Analysis and Multiple Comparisons.}
With $N=20$ runs per condition, our design achieves adequate power for detecting medium-to-large effects while remaining computationally feasible. A post-hoc power analysis \citep{cohen1988statistical,faul2009gpower} indicates that with the observed median standard deviation ($\tilde{s} \approx 1.2$), we have approximately $80\%$ power to detect a $1.0$-percentage-point difference at $\alpha = 0.05$ (two-tailed), and $99\%$ power to detect a $1.5$-point difference. However, we conduct approximately $75$ pairwise comparisons across model variants, datasets, and architectural families, which inflates the family-wise error rate \citep{benjamini1995controlling}. We therefore apply the Benjamini--Hochberg false discovery rate (FDR) procedure \citep{benjamini1995controlling} to all reported $p$-values, with the FDR controlled at $q = 0.05$. Comparisons that survive FDR correction are flagged with $^*$ in Tables~\ref{tab:all_comparisons_base_v_inst} , ~\ref{tab:all_comparisons_bonus} and \ref{tab:cross_scale}; those that do not are reported as exploratory trends. We additionally report Cohen's $d$ with Hedges' $g$ correction for small samples \citep{hedges1981distribution} to quantify effect size, following recent recommendations for reproducible research in machine learning \citep{simmons2011false,wagenmakers2012agenda}. All statistical computations were performed using \texttt{SciPy} \citep{virtanen2020scipy} and \texttt{statsmodels} \citep{seabold2010statsmodels}.

\begin{table*}[]
    \centering
    \begin{tabular}{llrrr}
    \toprule
     &  & layer & num\_hidden & lr \\
    Dataset & model\_name &  &  &  \\
    \midrule
    \multirow{6}{*}{\rotatebox{90}{Abg-CoQA}} & Llama-3-8b-b & 14 & 120 & 0.0005 \\
     & Llama-3-8b-i & 16 & 200 & 0.0005 \\
     & Llama-3.2-1b-b & 10 & 140 & 0.0005 \\
     & Llama-3.2-1b-i & 9 & 140 & 0.0005 \\
     & Llama-3.2-3b-b & 13 & 200 & 0.0001 \\
     & Llama-3.2-3b-i & 14 & 140 & 0.0001 \\
    \cline{1-5}
    \multirow{6}{*}{\rotatebox{90}{Abg-SciQA}} & Llama-3-8b-b & 16 & 200 & 0.0005 \\
     & Llama-3-8b-i & 12 & 200 & 0.0005 \\
     & Llama-3.2-1b-b & 14 & 50 & 0.0005 \\
     & Llama-3.2-1b-i & 3 & 120 & 0.0005 \\
     & Llama-3.2-3b-b & 4 & 140 & 0.0005 \\
     & Llama-3.2-3b-i & 3 & 120 & 0.0005 \\
    \cline{1-5}
    \multirow{6}{*}{\rotatebox{90}{AmbigQA}} & Llama-3-8b-b & 13 & 50 & 0.0001 \\
     & Llama-3-8b-i & 14 & 200 & 0.0005 \\
     & Llama-3.2-1b-b & 9 & 50 & 0.0001 \\
     & Llama-3.2-1b-i & 9 & 120 & 0.0005 \\
     & Llama-3.2-3b-b & 10 & 140 & 0.0001 \\
     & Llama-3.2-3b-i & 11 & 200 & 0.0001 \\
    \cline{1-5}
    \multirow{6}{*}{\rotatebox{90}{Clamber}} & Llama-3-8b-b & 12 & 140 & 0.0005 \\
     & Llama-3-8b-i & 18 & 200 & 0.0001 \\
     & Llama-3.2-1b-b & 11 & 50 & 0.0001 \\
     & Llama-3.2-1b-i & 10 & 50 & 0.0005 \\
     & Llama-3.2-3b-b & 18 & 50 & 0.0001 \\
     & Llama-3.2-3b-i & 9 & 140 & 0.0005 \\
    \cline{1-5}
    \multirow{6}{*}{\rotatebox{90}{TempAmbigQA}} & Llama-3-8b-b & 17 & 200 & 0.0005 \\
     & Llama-3-8b-i & 23 & 120 & 0.0001 \\
     & Llama-3.2-1b-b & 7 & 120 & 0.0001 \\
     & Llama-3.2-1b-i & 9 & 200 & 0.0001 \\
     & Llama-3.2-3b-b & 10 & 120 & 0.0005 \\
     & Llama-3.2-3b-i & 16 & 140 & 0.0001 \\
    \cline{1-5}
    \bottomrule
    \end{tabular}
    \caption{Best-performing probe configuration per model–dataset pair. For each model and dataset on the Llama model family, the table reports the decoder layer index where a frozen last-token representation yielded the highest test accuracy during a layer and hyperparameter search (grid search over learning rate and hidden width), along with the probe’s hidden width (m) and learning rate (lr).}
    \label{tab:bestphllama}
\end{table*}

\begin{table*}[]
    \centering
    \begin{tabular}{llrrr}
    \toprule
     &  & layer & num\_hidden & lr \\
    Dataset & model\_name &  &  &  \\
    \midrule
    \multirow{6}{*}{\rotatebox{90}{Abg-CoQA}} & Qwen3.5-0.8b-b & 12 & 120 & 0.0005 \\
     & Qwen3.5-0.8b-i & 11 & 200 & 0.0005 \\
     & Qwen3.5-2b-b & 12 & 120 & 0.0005 \\
     & Qwen3.5-2b-i & 15 & 200 & 0.0001 \\
     & Qwen3.5-4b-b & 17 & 120 & 0.0001 \\
     & Qwen3.5-4b-i & 20 & 120 & 0.0005 \\
     & Qwen3.5-9b-b & 19 & 140 & 0.0005 \\
     & Qwen3.5-9b-i & 17 & 120 & 0.0001 \\
    \cline{1-5}
    \multirow{6}{*}{\rotatebox{90}{Abg-SciQA}} & Qwen3.5-0.8b-b & 8 & 200 & 0.0005 \\
     & Qwen3.5-0.8b-i & 4 & 50 & 0.0005 \\
     & Qwen3.5-2b-b & 4 & 200 & 0.0005 \\
     & Qwen3.5-2b-i & 4 & 120 & 0.0005 \\
     & Qwen3.5-4b-b & 6 & 200 & 0.0005 \\
     & Qwen3.5-4b-i & 14 & 120 & 0.0005 \\
     & Qwen3.5-9b-b & 4 & 200 & 0.0001 \\
     & Qwen3.5-9b-i & 13 & 140 & 0.0001 \\
    \cline{1-5}
    \multirow{6}{*}{\rotatebox{90}{AmbigQA}} & Qwen3.5-0.8b-b & 19 & 120 & 0.0005 \\
     & Qwen3.5-0.8b-i & 18 & 50 & 0.0001 \\
     & Qwen3.5-2b-b & 14 & 200 & 0.0001 \\
     & Qwen3.5-2b-i & 18 & 140 & 0.0001 \\
     & Qwen3.5-4b-b & 21 & 200 & 0.0001 \\
     & Qwen3.5-4b-i & 18 & 120 & 0.0005 \\
     & Qwen3.5-9b-b & 17 & 120 & 0.0001 \\
     & Qwen3.5-9b-i & 21 & 120 & 0.0005 \\
    \cline{1-5}
    \multirow{6}{*}{\rotatebox{90}{Clamber}} & Qwen3.5-0.8b-b & 9 & 140 & 0.0005 \\
     & Qwen3.5-0.8b-i & 13 & 50 & 0.0001 \\
     & Qwen3.5-2b-b & 7 & 140 & 0.0001 \\
     & Qwen3.5-2b-i & 17 & 200 & 0.0005 \\
     & Qwen3.5-4b-b & 24 & 120 & 0.0001 \\
     & Qwen3.5-4b-i & 22 & 120 & 0.0001 \\
     & Qwen3.5-9b-b & 20 & 50 & 0.0001 \\
     & Qwen3.5-9b-i & 23 & 120 & 0.0001 \\
    \cline{1-5}
    \multirow{6}{*}{\rotatebox{90}{TempAmbigQA}} & Qwen3.5-0.8b-b & 16 & 200 & 0.0005\\
     & Qwen3.5-0.8b-i & 13 & 200 & 0.0001 \\
     & Qwen3.5-2b-b & 14 & 120 & 0.0001 \\
     & Qwen3.5-2b-i & 19 & 200 & 0.0005 \\
     & Qwen3.5-4b-b & 21 & 200 & 0.0005 \\
     & Qwen3.5-4b-i & 21 & 200 & 0.0001 \\
     & Qwen3.5-9b-b & 18 & 120 & 0.0001 \\
     & Qwen3.5-9b-i & 18 & 140 & 0.0005 \\
    \cline{1-5}
    \bottomrule
    \end{tabular}
    \caption{Best-performing probe configuration per model–dataset pair of the Qwen model family. For each model and dataset, the table reports the decoder layer index where a frozen last-token representation yielded the highest test accuracy during a layer and hyperparameter search (grid search over learning rate and hidden width), along with the probe’s hidden width (m) and learning rate (lr).}
    \label{tab:bestphqwen}
\end{table*}

\begin{table*}[]
    \centering
    \small
    \begin{tabular}{llccccccc}
    \toprule
    Comparison & Dataset & $\Delta$ & $t$ & df & $p$ & 95\% CI & $g$ & Sig. \\
    \midrule
    Llama-3-8b & Abg-CoQA & -2.91 & -4.730 & 37.95 & 0.0000 & [-4.16, -1.66] & -1.466 & $^*$ \\
    Llama-3-8b & Abg-SciQA & -0.01 & -0.620 & 33.10 & 0.5394 & [-0.04, 0.02] & -0.192 &  \\
    Llama-3-8b & AmbigQA & -0.63 & -2.537 & 37.94 & 0.0154 & [-1.13, -0.13] & -0.786 &  \\
    Llama-3-8b & Clamber & -0.28 & -0.622 & 28.83 & 0.5388 & [-1.20, 0.64] & -0.193 &  \\
    Llama-3-8b & TempAmbigQA & -1.00 & -3.056 & 20.78 & 0.0060 & [-1.68, -0.32] & -0.947 & $^*$ \\
    Llama-3.2-1b & Abg-CoQA & -0.15 & -0.251 & 32.68 & 0.8035 & [-1.37, 1.07] & -0.078 &  \\
    Llama-3.2-1b & Abg-SciQA & 0.00 & 0.000 & 23.17 & 1.0000 & [-0.04, 0.04] & 0.000 &  \\
    Llama-3.2-1b & AmbigQA & -1.02 & -3.060 & 29.90 & 0.0046 & [-1.70, -0.34] & -0.948 & $^*$ \\
    Llama-3.2-1b & Clamber & -0.88 & -2.553 & 24.43 & 0.0173 & [-1.59, -0.17] & -0.791 &  \\
    Llama-3.2-1b & TempAmbigQA & -0.77 & -1.643 & 24.78 & 0.1131 & [-1.74, 0.20] & -0.509 &  \\
    Llama-3.2-3b & Abg-CoQA & -1.41 & -1.773 & 28.70 & 0.0868 & [-3.04, 0.22] & -0.550 &  \\
    Llama-3.2-3b & Abg-SciQA & 0.00 & 0.000 & 33.10 & 1.0000 & [-0.03, 0.03] & 0.000 &  \\
    Llama-3.2-3b & AmbigQA & -1.41 & -3.640 & 37.98 & 0.0008 & [-2.19, -0.63] & -1.128 & $^*$ \\
    Llama-3.2-3b & Clamber & 1.34 & 1.586 & 25.57 & 0.1250 & [-0.40, 3.08] & 0.492 &  \\
    Llama-3.2-3b & TempAmbigQA & -0.45 & -1.644 & 37.75 & 0.1085 & [-1.00, 0.10] & -0.509 &  \\
    Qwen3.5-0.8b & Abg-CoQA & -0.55 & -0.820 & 26.52 & 0.4193 & [-1.93, 0.83] & -0.254 &  \\
    Qwen3.5-0.8b & Abg-SciQA & 0.03 & 1.240 & 33.10 & 0.2236 & [-0.02, 0.08] & 0.384 &  \\
    Qwen3.5-0.8b & AmbigQA & -0.24 & -0.927 & 36.78 & 0.3598 & [-0.76, 0.28] & -0.287 &  \\
    Qwen3.5-0.8b & Clamber & 0.53 & 0.982 & 36.14 & 0.3325 & [-0.56, 1.62] & 0.304 &  \\
    Qwen3.5-0.8b & TempAmbigQA & 0.09 & 0.298 & 37.90 & 0.7674 & [-0.52, 0.70] & 0.092 &  \\
    Qwen3.5-2b & Abg-CoQA & -0.81 & -1.283 & 37.84 & 0.2072 & [-2.09, 0.47] & -0.398 &  \\
    Qwen3.5-2b & Abg-SciQA & 0.03 & 1.362 & 26.22 & 0.1847 & [-0.02, 0.08] & 0.422 &  \\
    Qwen3.5-2b & AmbigQA & -0.33 & -0.902 & 33.17 & 0.3736 & [-1.07, 0.41] & -0.280 &  \\
    Qwen3.5-2b & Clamber & -0.28 & -0.967 & 33.54 & 0.3406 & [-0.87, 0.31] & -0.300 &  \\
    Qwen3.5-2b & TempAmbigQA & 0.07 & 0.434 & 26.07 & 0.6677 & [-0.26, 0.40] & 0.135 &  \\
    Qwen3.5-4b & Abg-CoQA & -3.36 & -9.241 & 36.78 & 0.0000 & [-4.10, -2.62] & -2.864 & $^*$ \\
    Qwen3.5-4b & Abg-SciQA & 0.01 & 0.620 & 33.10 & 0.5394 & [-0.02, 0.04] & 0.192 &  \\
    Qwen3.5-4b & AmbigQA & 0.36 & 1.481 & 33.41 & 0.1480 & [-0.13, 0.85] & 0.459 &  \\
    Qwen3.5-4b & Clamber & 0.06 & 0.145 & 31.85 & 0.8856 & [-0.78, 0.90] & 0.045 &  \\
    Qwen3.5-4b & TempAmbigQA & 0.24 & 0.703 & 29.36 & 0.4874 & [-0.46, 0.94] & 0.218 &  \\
    Qwen3.5-9b & Abg-CoQA & -1.31 & -2.886 & 37.95 & 0.0064 & [-2.23, -0.39] & -0.895 & $^*$ \\
    Qwen3.5-9b & Abg-SciQA & 0.01 & 0.791 & 38.00 & 0.4341 & [-0.02, 0.04] & 0.245 &  \\
    Qwen3.5-9b & AmbigQA & 0.05 & 0.132 & 37.07 & 0.8958 & [-0.72, 0.82] & 0.041 &  \\
    Qwen3.5-9b & Clamber & -0.53 & -1.992 & 27.50 & 0.0563 & [-1.08, 0.02] & -0.618 &  \\
    Qwen3.5-9b & TempAmbigQA & 0.08 & 0.260 & 31.16 & 0.7967 & [-0.55, 0.71] & 0.081 &  \\
    \bottomrule
    \end{tabular}
    \caption{Welch--Satterthwaite comparisons for all base vs. instruction-tuned versions of the same model. $\Delta$ = Mean$_\text{base}$ - Mean$_\text{instruct}$. $g$ = Hedges' $g$ effect size. $^*$ = significant after Benjamini--Hochberg FDR correction at $q = 0.05$ across all comparisons.}
    \label{tab:all_comparisons_base_v_inst}
\end{table*}

\begin{table*}[]
    \centering
    \small
    \begin{tabular}{llccccccc}
    \toprule
    Comparison & Dataset & $\Delta$ & $t$ & df & $p$ & 95\% CI & $g$ & Sig. \\
    \midrule
    Llama-3.2-1b vs Qwen3.5-0.8b & Abg-CoQA & 1.10 & 1.393 & 36.60 & 0.1720 & [-0.50, 2.70] & 0.432 &  \\
    Llama-3.2-1b vs Qwen3.5-0.8b & Abg-SciQA & -0.02 & -1.333 & 27.94 & 0.1932 & [-0.05, 0.01] & -0.413 &  \\
    Llama-3.2-1b vs Qwen3.5-0.8b & AmbigQA & 0.31 & 0.880 & 33.60 & 0.3851 & [-0.41, 1.03] & 0.273 &  \\
    Llama-3.2-1b vs Qwen3.5-0.8b & Clamber & -0.75 & -1.704 & 22.20 & 0.1023 & [-1.66, 0.16] & -0.528 &  \\
    Llama-3.2-1b vs Qwen3.5-0.8b & TempAmbigQA & 0.55 & 1.139 & 27.22 & 0.2648 & [-0.44, 1.54] & 0.353 &  \\
    Llama-3.2-3b vs Qwen3.5-2b & Abg-CoQA & -0.05 & -0.059 & 32.74 & 0.9530 & [-1.76, 1.66] & -0.018 &  \\
    Llama-3.2-3b vs Qwen3.5-2b & Abg-SciQA & -0.01 & -0.791 & 38.00 & 0.4341 & [-0.04, 0.02] & -0.245 &  \\
    Llama-3.2-3b vs Qwen3.5-2b & AmbigQA & 0.11 & 0.270 & 37.49 & 0.7885 & [-0.71, 0.93] & 0.084 &  \\
    Llama-3.2-3b vs Qwen3.5-2b & Clamber & 1.18 & 1.449 & 22.56 & 0.1610 & [-0.51, 2.87] & 0.449 &  \\
    Llama-3.2-3b vs Qwen3.5-2b & TempAmbigQA & -0.98 & -4.985 & 23.57 & 0.0000 & [-1.39, -0.57] & -1.545 & $^*$ \\
    Llama-3-8b vs Qwen3.5-4b & Abg-CoQA & 0.25 & 0.490 & 32.75 & 0.6275 & [-0.79, 1.29] & 0.152 &  \\
    Llama-3-8b vs Qwen3.5-4b & Abg-SciQA & -0.01 & -0.791 & 38.00 & 0.4341 & [-0.04, 0.02] & -0.245 &  \\
    Llama-3-8b vs Qwen3.5-4b & AmbigQA & 0.25 & 1.138 & 36.11 & 0.2626 & [-0.20, 0.70] & 0.353 &  \\
    Llama-3-8b vs Qwen3.5-4b & Clamber & 0.88 & 2.898 & 37.93 & 0.0062 & [0.27, 1.49] & 0.898 & $^*$ \\
    Llama-3-8b vs Qwen3.5-4b & TempAmbigQA & -0.92 & -2.099 & 37.84 & 0.0425 & [-1.81, -0.03] & -0.651 &  \\
    Llama-3-8b vs Qwen3.5-9b & Abg-CoQA & -0.10 & -0.188 & 34.97 & 0.8517 & [-1.18, 0.98] & -0.058 &  \\
    Llama-3-8b vs Qwen3.5-9b & Abg-SciQA & -0.01 & -0.791 & 38.00 & 0.4341 & [-0.04, 0.02] & -0.245 &  \\
    Llama-3-8b vs Qwen3.5-9b & AmbigQA & -0.43 & -1.280 & 31.01 & 0.2100 & [-1.12, 0.26] & -0.397 &  \\
    Llama-3-8b vs Qwen3.5-9b & Clamber & 0.16 & 0.502 & 37.38 & 0.6183 & [-0.49, 0.81] & 0.156 &  \\
    Llama-3-8b vs Qwen3.5-9b & TempAmbigQA & -1.03 & -2.885 & 27.83 & 0.0075 & [-1.76, -0.30] & -0.894 & $^*$ \\
    Llama-3.2-1b-i vs Qwen3.5-0.8b-i & Abg-CoQA & 0.70 & 1.634 & 37.03 & 0.1107 & [-0.17, 1.57] & 0.507 &  \\
    Llama-3.2-1b-i vs Qwen3.5-0.8b-i & Abg-SciQA & 0.01 & 0.351 & 38.00 & 0.7273 & [-0.05, 0.07] & 0.109 &  \\
    Llama-3.2-1b-i vs Qwen3.5-0.8b-i & AmbigQA & 1.09 & 4.690 & 37.99 & 0.0000 & [0.62, 1.56] & 1.453 & $^*$ \\
    Llama-3.2-1b-i vs Qwen3.5-0.8b-i & Clamber & 0.66 & 1.420 & 37.94 & 0.1639 & [-0.28, 1.60] & 0.440 &  \\
    Llama-3.2-1b-i vs Qwen3.5-0.8b-i & TempAmbigQA & 1.41 & 5.059 & 35.99 & 0.0000 & [0.84, 1.98] & 1.568 & $^*$ \\
    Llama-3.2-3b-i vs Qwen3.5-2b-i & Abg-CoQA & 0.55 & 0.969 & 37.10 & 0.3390 & [-0.60, 1.70] & 0.300 &  \\
    Llama-3.2-3b-i vs Qwen3.5-2b-i & Abg-SciQA & 0.02 & 0.827 & 33.10 & 0.4142 & [-0.03, 0.07] & 0.256 &  \\
    Llama-3.2-3b-i vs Qwen3.5-2b-i & AmbigQA & 1.19 & 3.460 & 34.86 & 0.0014 & [0.49, 1.89] & 1.072 & $^*$ \\
    Llama-3.2-3b-i vs Qwen3.5-2b-i & Clamber & -0.44 & -1.199 & 27.83 & 0.2407 & [-1.19, 0.31] & -0.372 &  \\
    Llama-3.2-3b-i vs Qwen3.5-2b-i & TempAmbigQA & -0.46 & -1.843 & 34.85 & 0.0738 & [-0.97, 0.05] & -0.571 &  \\
    Llama-3-8b-i vs Qwen3.5-4b-i & Abg-CoQA & -0.20 & -0.400 & 28.74 & 0.6922 & [-1.22, 0.82] & -0.124 &  \\
    Llama-3-8b-i vs Qwen3.5-4b-i & Abg-SciQA & 0.01 & 0.527 & 38.00 & 0.6012 & [-0.03, 0.05] & 0.163 &  \\
    Llama-3-8b-i vs Qwen3.5-4b-i & AmbigQA & 1.24 & 4.605 & 37.48 & 0.0000 & [0.69, 1.79] & 1.427 & $^*$ \\
    Llama-3-8b-i vs Qwen3.5-4b-i & Clamber & 1.22 & 2.299 & 37.42 & 0.0272 & [0.15, 2.29] & 0.712 &  \\
    Llama-3-8b-i vs Qwen3.5-4b-i & TempAmbigQA & 0.32 & 1.804 & 25.64 & 0.0829 & [-0.04, 0.68] & 0.559 &  \\
    Llama-3-8b-i vs Qwen3.5-9b-i & Abg-CoQA & 1.50 & 2.727 & 34.95 & 0.0099 & [0.38, 2.62] & 0.845 &  \\
    Llama-3-8b-i vs Qwen3.5-9b-i & Abg-SciQA & 0.01 & 0.620 & 33.10 & 0.5394 & [-0.02, 0.04] & 0.192 &  \\
    Llama-3-8b-i vs Qwen3.5-9b-i & AmbigQA & 0.25 & 0.822 & 34.71 & 0.4167 & [-0.37, 0.87] & 0.255 &  \\
    Llama-3-8b-i vs Qwen3.5-9b-i & Clamber & -0.09 & -0.217 & 22.22 & 0.8302 & [-0.95, 0.77] & -0.067 &  \\
    Llama-3-8b-i vs Qwen3.5-9b-i & TempAmbigQA & 0.05 & 0.183 & 21.61 & 0.8563 & [-0.52, 0.62] & 0.057 &  \\
    \bottomrule
    \end{tabular}
    \caption{Welch--Satterthwaite comparisons for cross-family model pairs. $\Delta$ = Mean$_A$ - Mean$_B$. $g$ = Hedges' $g$ effect size. $^*$ = significant after Benjamini--Hochberg FDR correction at $q = 0.05$.}
    \label{tab:all_comparisons_bonus}
\end{table*}

\begin{table*}[]
    \centering
    \small
    \begin{tabular}{llcccccccc}
    \toprule
    Comparison & Dataset & $\Delta$ & $t$ & df & $p$ & 95\% CI & $g$ & VR & Sig. \\
    \midrule
    Llama 3.2-1b vs 3.2-3b (b) & Abg-CoQA & -0.05 & -0.058 & 34.30 & = .9542 & [-1.81, 1.71] & -0.018 & 1.41 &  \\
    Llama 3.2-1b vs 3.2-3b (b) & Abg-SciQA & -0.02 & -1.789 & 35.24 & = .0822 & [-0.04, 0.00] & -0.554 & 1.33 &  \\
    Llama 3.2-1b vs 3.2-3b (b) & AmbigQA & -0.69 & -1.738 & 37.81 & = .0904 & [-1.49, 0.11] & -0.539 & 1.07 &  \\
    Llama 3.2-1b vs 3.2-3b (b) & Clamber & -2.03 & -2.577 & 19.95 & = .0180 & [-3.67, -0.39] & -0.799 & 6.33$^\dagger$ &  \\
    Llama 3.2-1b vs 3.2-3b (b) & TempAmbigQA & -0.17 & -0.359 & 25.67 & = .7227 & [-1.14, 0.80] & -0.111 & 2.35$^\dagger$ &  \\
    Llama 3.2-3b vs 3-8b (b) & Abg-CoQA & 0.40 & 0.486 & 31.31 & = .6306 & [-1.28, 2.08] & 0.151 & 1.65 &  \\
    Llama 3.2-3b vs 3-8b (b) & Abg-SciQA & 0.00 & 0.000 & 38.00 & = 1.0000 & [-0.03, 0.03] & 0.000 & 1.00 &  \\
    Llama 3.2-3b vs 3-8b (b) & AmbigQA & -1.02 & -3.181 & 32.22 & = .0032 & [-1.67, -0.37] & -0.986 & 1.57 & $^*$ \\
    Llama 3.2-3b vs 3-8b (b) & Clamber & -0.63 & -0.782 & 21.76 & = .4429 & [-2.30, 1.04] & -0.242 & 3.70$^\dagger$ &  \\
    Llama 3.2-3b vs 3-8b (b) & TempAmbigQA & -0.34 & -0.920 & 30.50 & = .3650 & [-1.09, 0.41] & -0.285 & 1.72 &  \\
    Llama 3.2-1b vs 3.2-3b (i) & Abg-CoQA & -1.31 & -2.659 & 37.45 & = .0115 & [-2.31, -0.31] & -0.824 & 1.13 & $^*$ \\
    Llama 3.2-1b vs 3.2-3b (i) & Abg-SciQA & -0.02 & -0.827 & 33.10 & = .4142 & [-0.07, 0.03] & -0.256 & 1.50 &  \\
    Llama 3.2-1b vs 3.2-3b (i) & AmbigQA & -1.08 & -3.357 & 30.76 & = .0021 & [-1.74, -0.42] & -1.040 & 1.70 & $^*$ \\
    Llama 3.2-1b vs 3.2-3b (i) & Clamber & 0.19 & 0.413 & 37.98 & = .6820 & [-0.74, 1.12] & 0.128 & 1.02 &  \\
    Llama 3.2-1b vs 3.2-3b (i) & TempAmbigQA & 0.15 & 0.566 & 37.11 & = .5746 & [-0.39, 0.69] & 0.176 & 1.17 &  \\
    Llama 3.2-3b vs 3-8b (i) & Abg-CoQA & -1.10 & -1.909 & 36.80 & = .0641 & [-2.27, 0.07] & -0.592 & 1.20 &  \\
    Llama 3.2-3b vs 3-8b (i) & Abg-SciQA & -0.01 & -0.527 & 38.00 & = .6012 & [-0.05, 0.03] & -0.163 & 1.00 &  \\
    Llama 3.2-3b vs 3-8b (i) & AmbigQA & -0.24 & -0.727 & 32.48 & = .4722 & [-0.91, 0.43] & -0.225 & 1.55 &  \\
    Llama 3.2-3b vs 3-8b (i) & Clamber & -2.25 & -4.359 & 36.69 & < .001 & [-3.30, -1.20] & -1.351 & 1.21 & $^*$ \\
    Llama 3.2-3b vs 3-8b (i) & TempAmbigQA & -0.89 & -4.181 & 23.45 & < .001 & [-1.33, -0.45] & -1.296 & 2.90$^\dagger$ & $^*$ \\
    Qwen3.5 0.8b vs 2b (b) & Abg-CoQA & -1.20 & -1.569 & 35.34 & = .1255 & [-2.75, 0.35] & -0.486 & 1.33 &  \\
    Qwen3.5 0.8b vs 2b (b) & Abg-SciQA & -0.01 & -0.620 & 33.10 & = .5394 & [-0.04, 0.02] & -0.192 & 1.50 &  \\
    Qwen3.5 0.8b vs 2b (b) & AmbigQA & -0.89 & -2.449 & 32.75 & = .0199 & [-1.63, -0.15] & -0.759 & 1.53 &  \\
    Qwen3.5 0.8b vs 2b (b) & Clamber & -0.10 & -0.206 & 30.04 & = .8382 & [-1.09, 0.89] & -0.064 & 1.77 &  \\
    Qwen3.5 0.8b vs 2b (b) & TempAmbigQA & -1.70 & -7.804 & 22.66 & < .001 & [-2.15, -1.25] & -2.419 & 3.21$^\dagger$ & $^*$ \\
    Qwen3.5 2b vs 4b (b) & Abg-CoQA & 0.70 & 1.299 & 31.32 & = .2034 & [-0.40, 1.80] & 0.403 & 1.65 &  \\
    Qwen3.5 2b vs 4b (b) & Abg-SciQA & 0.00 & 0.000 & 38.00 & = 1.0000 & [-0.03, 0.03] & 0.000 & 1.00 &  \\
    Qwen3.5 2b vs 4b (b) & AmbigQA & -0.88 & -2.640 & 26.35 & = .0137 & [-1.56, -0.20] & -0.818 & 2.23$^\dagger$ & $^*$ \\
    Qwen3.5 2b vs 4b (b) & Clamber & -0.93 & -2.866 & 37.71 & = .0068 & [-1.59, -0.27] & -0.888 & 1.09 & $^*$ \\
    Qwen3.5 2b vs 4b (b) & TempAmbigQA & -0.28 & -0.913 & 20.78 & = .3715 & [-0.92, 0.36] & -0.283 & 4.62$^\dagger$ &  \\
    Qwen3.5 4b vs 9b (b) & Abg-CoQA & -0.35 & -0.831 & 37.46 & = .4114 & [-1.20, 0.50] & -0.257 & 1.13 &  \\
    Qwen3.5 4b vs 9b (b) & Abg-SciQA & 0.00 & 0.000 & 38.00 & = 1.0000 & [-0.03, 0.03] & 0.000 & 1.00 &  \\
    Qwen3.5 4b vs 9b (b) & AmbigQA & -0.68 & -2.131 & 27.09 & = .0423 & [-1.33, -0.03] & -0.661 & 2.11$^\dagger$ &  \\
    Qwen3.5 4b vs 9b (b) & Clamber & -0.72 & -2.219 & 37.71 & = .0326 & [-1.38, -0.06] & -0.688 & 1.09 &  \\
    Qwen3.5 4b vs 9b (b) & TempAmbigQA & -0.11 & -0.324 & 28.89 & = .7480 & [-0.80, 0.58] & -0.101 & 1.89 &  \\
    Qwen3.5 0.8b vs 2b (i) & Abg-CoQA & -1.46 & -2.846 & 32.40 & = .0076 & [-2.50, -0.42] & -0.882 & 1.56 & $^*$ \\
    Qwen3.5 0.8b vs 2b (i) & Abg-SciQA & -0.01 & -0.351 & 38.00 & = .7273 & [-0.07, 0.05] & -0.109 & 1.00 &  \\
    Qwen3.5 0.8b vs 2b (i) & AmbigQA & -0.98 & -3.737 & 36.48 & < .001 & [-1.51, -0.45] & -1.158 & 1.23 & $^*$ \\
    Qwen3.5 0.8b vs 2b (i) & Clamber & -0.91 & -2.440 & 27.52 & = .0214 & [-1.67, -0.15] & -0.756 & 2.05$^\dagger$ &  \\
    Qwen3.5 0.8b vs 2b (i) & TempAmbigQA & -1.72 & -6.510 & 33.29 & < .001 & [-2.26, -1.18] & -2.018 & 1.48 & $^*$ \\
    Qwen3.5 2b vs 4b (i) & Abg-CoQA & -1.85 & -3.774 & 29.18 & < .001 & [-2.85, -0.85] & -1.170 & 1.86 & $^*$ \\
    Qwen3.5 2b vs 4b (i) & Abg-SciQA & -0.02 & -0.827 & 33.10 & = .4142 & [-0.07, 0.03] & -0.256 & 1.50 &  \\
    Qwen3.5 2b vs 4b (i) & AmbigQA & -0.19 & -0.664 & 38.00 & = .5108 & [-0.77, 0.39] & -0.206 & 1.01 &  \\
    Qwen3.5 2b vs 4b (i) & Clamber & -0.59 & -1.524 & 26.85 & = .1392 & [-1.38, 0.20] & -0.472 & 2.15$^\dagger$ &  \\
    Qwen3.5 2b vs 4b (i) & TempAmbigQA & -0.11 & -0.500 & 37.62 & = .6201 & [-0.56, 0.34] & -0.155 & 1.11 &  \\
    Qwen3.5 4b vs 9b (i) & Abg-CoQA & 1.70 & 4.241 & 34.33 & < .001 & [0.89, 2.51] & 1.315 & 1.40 & $^*$ \\
    Qwen3.5 4b vs 9b (i) & Abg-SciQA & 0.00 & 0.000 & 33.10 & = 1.0000 & [-0.03, 0.03] & 0.000 & 1.50 &  \\
    Qwen3.5 4b vs 9b (i) & AmbigQA & -0.99 & -3.115 & 36.57 & = .0036 & [-1.63, -0.35] & -0.966 & 1.22 & $^*$ \\
    Qwen3.5 4b vs 9b (i) & Clamber & -1.31 & -3.542 & 23.12 & = .0017 & [-2.07, -0.55] & -1.098 & 3.02$^\dagger$ & $^*$ \\
    Qwen3.5 4b vs 9b (i) & TempAmbigQA & -0.27 & -0.870 & 31.69 & = .3907 & [-0.90, 0.36] & -0.270 & 1.62 &  \\
    \bottomrule
    \end{tabular}
    \caption{Welch--Satterthwaite comparisons for adjacent model scales within the same family. $\Delta$ = Mean$_\text{smaller}$ - Mean$_\text{larger}$. $g$ = Hedges' $g$ effect size. VR = variance ratio (SD$_{\text{max}}$/SD$_{\text{min}}$). $^\dagger$ = variance ratio $>$ 2, indicating substantial heteroscedasticity. $^*$ = significant after Benjamini--Hochberg FDR correction at $q = 0.05$ within the cross-scale family.}
    \label{tab:cross_scale}
\end{table*}

\end{document}